\documentclass[10pt,letterpaper]{fairpreprint}
\usepackage{amsmath,float,accsupp,tikz}
\usetikzlibrary{arrows.meta}
\definecolor{memoryblue}{HTML}{2166AC}
\definecolor{observedteal}{HTML}{15756D}
\definecolor{crossedpurple}{HTML}{6F51A0}
\definecolor{offslate}{HTML}{435368}
\definecolor{baselineorange}{HTML}{AC4B1D}
\definecolor{lowmassteal}{HTML}{00796E}
\definecolor{citationblue}{HTML}{244B85}
\definecolor{crossrefred}{HTML}{893745}
\newcommand{\resultnum}[1]{\textcolor{memoryblue}{#1}}
\hypersetup{colorlinks=true,linkcolor=crossrefred,citecolor=citationblue,urlcolor=citationblue,
  pdftitle={Action-Efficient Planning with Memory-Augmented Latent World Models},
  pdfauthor={Dongkyu Cho and Rumi Chunara}}
\titlespacing*{\section}{0pt}{2.3ex plus .5ex minus .2ex}{1ex}
\titlespacing*{\subsection}{0pt}{1.65ex plus .4ex minus .2ex}{.7ex}
\title{Action-Efficient Planning with\\Memory-Augmented Latent World Models}
\author{Dongkyu Cho}
\author{Rumi Chunara}
\affiliation{New York University}
\authoremails{%
  \BeginAccSupp{method=escape,ActualText={dongkyu.cho@nyu.edu, rumi.chunara@nyu.edu}}%
  \texttt{\{\href{mailto:dongkyu.cho@nyu.edu}{dongkyu.cho},\href{mailto:rumi.chunara@nyu.edu}{rumi.chunara}\}@nyu.edu}%
  \EndAccSupp{}%
}
\abstract{
Latent world models let robots predict the consequences of candidate actions. When the dynamics change at deployment, can a robot use its prediction errors to reach its current goal sooner? We add a small external \textcolor{memoryblue}{action-gated memory} that starts blank on each attempt. Every five actions, the robot compares the predicted outcome with the observed one and updates the memory. At the next replan, each candidate action controls how strongly the stored correction affects its forecast. In simulated pushing across seven object shapes, adding memory to AdaJEPA's standard weight updates let a sampling planner reach \resultnum{about 12\% more goals by action 50} on an initial set of goals and again on a fresh set drawn from different episodes. Under a full action budget, the planner used \resultnum{3--4 fewer actions per attempt} on average, even as AdaJEPA caught up on many of the same goals. With model weights frozen, enabling memory writes on 64 L-block and square goals saved 29 actions per attempt with sampling and 19 with gradient planning.
}

\begin{document}
\maketitle

\begin{figure}[!ht]\centering
\includegraphics[width=.94\linewidth]{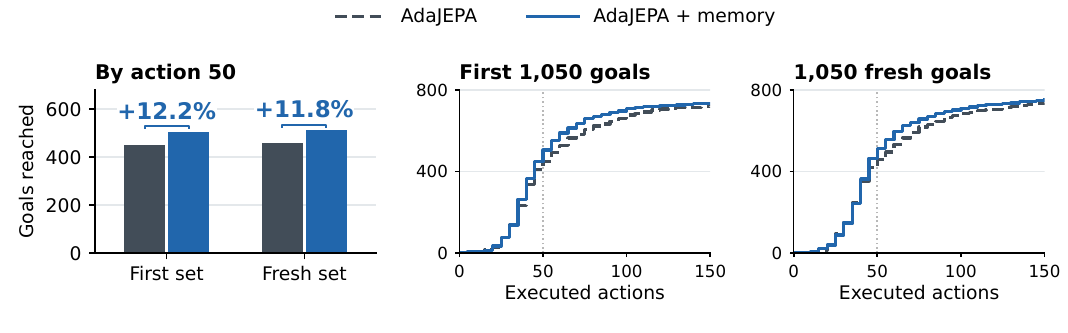}
\caption{\textbf{With memory, the sampling planner reaches about 12\% more pushing goals by action 50.} AdaJEPA reached 450 of the first 1,050 goals and 457 of 1,050 fresh goals. Adding memory raised those counts to 505 and 511, gains of 55 and 54 goals (paired 95\% intervals 29--81 and 29--79). The fresh goals came from disjoint episodes. The checkpoint and sampling planner (CEM) were the same in both comparisons. With a 150-action budget, memory saved 3.85 and 3.45 actions per attempt.}\label{fig:pushobj}

\end{figure}

\section{Introduction}
A robot can plan toward a visual goal by using a latent world model to predict what it would see after different sequences of actions \citep{hafner2019planet,zhou2025dinowm}. At deployment, a familiar action can have an unfamiliar effect when the robot encounters a new object or surface. The next observation tells the planner where the robot ended up. It also reveals how the outcome differed from the model's forecast.

Test-time adaptation uses this discrepancy to improve future predictions. AdaJEPA, for example, updates its world model between replans using the transitions the robot collects while pursuing its goal \citep{wang2026adajepa}. When actions are scarce, the question is whether an update changes a decision soon enough to save a move. A push that falls short gives the planner a reason to revise its forecast for another push in the same direction. A push in the opposite direction may call for a different correction.

We give the planner a way to make that distinction with \textcolor{memoryblue}{\emph{action-gated memory}}, a small writable module outside the pretrained model weights. After each block of five executed actions, the error in predicting the observed outcome updates the memory. At the next replan, each candidate action controls how strongly the stored correction enters its forecast. The memory starts blank on every attempt and learns from the same interactions as AdaJEPA's weight updates (\Cref{fig:attachment}).

In simulated pushing across seven object shapes, adding memory to AdaJEPA's standard one-step update let a sampling planner reach \resultnum{about 12\% more goals by action 50} and use \resultnum{3--4 fewer actions per attempt} under a 150-action budget. Both gains repeated on fresh goals (\Cref{fig:pushobj,tab:actions}). In PointMaze, the sampling planner reached more goals by action 50 with memory only in the low-mass setting (\Cref{fig:pointmaze}). With equal tuning budgets on pushing, weight updates alone used fewer actions than updates with memory (\Cref{sec:gate-test}). With model weights frozen, enabling writes saved 29 actions per attempt with sampling and 19 with gradient planning on 64 L-block and square goals (\Cref{fig:pairs}). We state our contribution as follows:
\begin{itemize}
  \setlength{\itemsep}{0pt}
  \setlength{\parsep}{0pt}
  \setlength{\parskip}{2pt}

  \item \textbf{Action-gated memory.}
  Each action scales one vector per attention head in a 12\,KiB module
  (\Cref{fig:attachment}).

  \item \textbf{Reaching pushing goals sooner.}
  On two disjoint sets of simulated pushing goals, adding memory to
  AdaJEPA's standard update let the sampling planner reach
  \resultnum{about 12\% more goals by action 50} and use
  \resultnum{3--4 fewer actions per attempt} under a 150-action budget
  (\Cref{fig:pushobj,tab:actions}).

  \item \textbf{Adaptation with frozen weights.}
  Across various tasks, enabling memory writes saves the number of actions per attempt to reach the goal,
  29 actions with sampling and 19 with gradient planning
  (\Cref{fig:pairs}).
\end{itemize}

\section{Related Works}
\subsection{Planning with Latent World Models}
A latent world model gives a planner a way to compare actions by their predicted outcomes. \citet{hafner2019planet} learned dynamics from pixels and selected actions by rolling the model forward. DINO-WM scores candidate actions by how closely their predicted DINOv2 patch features match a goal image \citep{oquab2023dinov2,zhou2025dinowm}, while LeWorldModel learns its visual representation and dynamics jointly \citep{maes2026lewm}. Each time the robot acts, it gets to compare a forecast with what actually happened. AdaJEPA uses that comparison to adapt the model before the planner chooses its next action \citep{wang2026adajepa}.

\subsection{Memory modules}
A separate memory lets a model change its predictions while retaining its pretrained parameters. Learned prefixes supply attention with trainable vectors, and Cartridges fit a compact cache for repeated queries about a source \citep{li2021prefix,eyuboglu2025cartridges}. \citet{pinon2026memoire} condition a JEPA predictor on transitions stored across episodes in the same environment. Titans updates its memory as a sequence unfolds \citep{behrouz2025titans}. Over longer timescales, replay can preserve earlier skills using stored examples \citep{cho2026forgetforgettingcontinuallearning} or self-generated samples \citep{marek2026forgettinglanguagemodelscapacity}. Here the memory lasts for one attempt. The robot writes after an executed action and reads while deciding what to do next.

\section{Action-gated memory}\label{sec:memory}
\begin{figure}[H]\centering
\captionsetup{skip=5pt}
\resizebox{\linewidth}{!}{\input{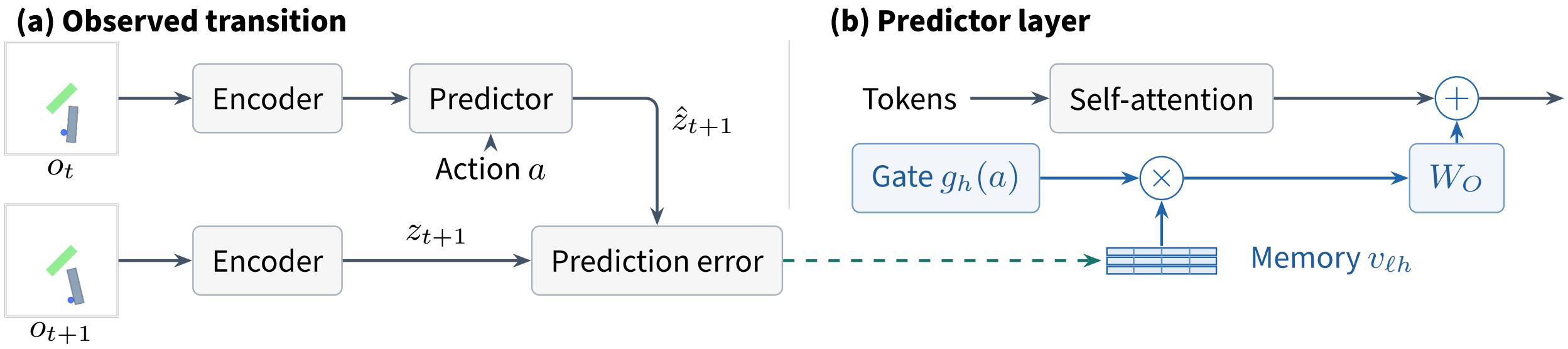}}
\caption{\textbf{How action-gated memory changes a prediction.} (a) After five executed actions, the model compares its forecast with the encoded observation. The dashed arrow shows the resulting update to memory, which starts blank on each attempt. (b) During planning, each candidate action scales one memory vector per head. The layer's existing projection $W_O$ maps the concatenated vectors into a correction that is added to the attention output.}\label{fig:attachment}
\end{figure}

\subsection{Writing from an executed action}
Both controllers choose the same first action block because the memory starts at zero. After five executed actions, one Adam step on AdaJEPA's latent prediction loss updates the memory using up to five recent action blocks and their observed outcomes. The joint controller uses the same backward pass to update the encoder head and final predictor components. All updates use experience from the current attempt.

\subsection{Reading while comparing candidate actions}
For each predictor layer $\ell$ and attention head $h$, we store one vector $\textcolor{memoryblue}{v_{\ell h}}$. Let $e(a)$ be the embedding of a candidate action block, $e(0)$ the embedding of a zero command, and $p_h$ a fixed direction obtained by embedding opposing pushes. Head $h$ reads its vector with gain
\[
 g_h(a)=1+\tanh\!\big((e(a)-e(0))^\top p_h\big).
\]
We concatenate $g_h(a)\textcolor{memoryblue}{v_{\ell h}}$ across heads, apply the layer's existing output projection and add the result to its attention output (\Cref{fig:attachment}). Storing all 6,144 values at 16 bits takes 12\,KiB. Online optimization also uses a recent-observation buffer and optimizer state.

During search, both the memory and the weights stay fixed. On the memory branch, each candidate action sets the read strength of each head (\Cref{fig:gate-read}). We test the contribution of the gate by holding this strength constant across actions in an equally large memory (\Cref{sec:gate-test}).

\section{When does adaptation save an action?}\label{sec:when}
Consider two planners that reach the same goal after 45 and 75 actions. At a deadline of 150 actions, both count as successes. At 50 actions, only the first planner has finished. We therefore measure both the fraction of goals reached by a given budget and the number of actions spent per attempt. We check for success after every five executed actions. If $T$ is the first successful checkpoint, the cost at budget $B$ is $\min(T,B)$, with an unsuccessful attempt charged all $B$ actions. Averaging over every assigned goal gives credit for earlier arrivals without dropping the difficult attempts.

Pairing the planners on the same goals reveals two different paths to the totals in \Cref{fig:pushobj}. On the fresh goal set, 114 goals had been reached only with memory by action 50, and 60 only with weight updates alone. That left memory ahead by \resultnum{54 goals}. How many of those goals could the other planner reach by action 150?

\begin{figure}[!ht]\centering
\includegraphics[width=.94\linewidth]{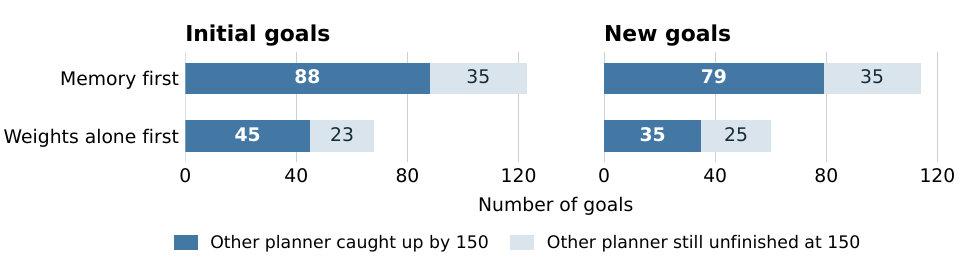}
\caption{\textbf{AdaJEPA eventually reached most of the goals where memory had an early lead.} Each bar counts goals reached by only one sampling planner by action 50. Its two segments show whether the other planner reached the same goal by action 150. Goals that both or neither had reached at action 50 are outside these bars.}\label{fig:catchup}
\end{figure}

AdaJEPA eventually reached 79 of the 114 early memory successes on the second set and 88 of 123 on the first (\Cref{fig:catchup}). Catch-up also occurred in the other direction. For example, on the second set memory later solved 35 of the 60 goals that initially favored AdaJEPA. A deadline-only comparison assigns equal credit whenever both controllers finish, regardless of how many extra actions one needed. This makes the next planning decision a natural place to use feedback from the current attempt.

\section{Experiments}
\subsection{Experimental setup}
We use AdaJEPA's released checkpoints, visual goals and simulator success criteria \citep{wang2026adajepa}. The checkpoints pair a ResNet image encoder \citep{he2016resnet} with a transformer that predicts future latent states from actions \citep{vaswani2017attention,wang2026straight}. The sampling planner uses the cross-entropy method (CEM) to refit its search distribution to the best candidate sequences, as in earlier model-based control \citep{chua2018pets}. The gradient planner differentiates predicted goal cost with respect to the actions. Both execute five actions before replanning.

Within each comparison, controllers share starts, goals, planner seeds and their first five actions. The AdaJEPA baseline updates its final predictor components and encoder head at learning rates of $5\times10^{-4}$ and $10^{-5}$, respectively. Joint adaptation adds a memory update at $5\times10^{-3}$. Each attempt starts from the released weights and a blank memory.

PushObj builds on the planar pushing task of \citet{florence2022ibc}, the Push-T environment of \citet{chi2023diffusion}, and the shape variations in DINO-WM \citep{zhou2025dinowm}. We use AdaJEPA's contact-focused evaluation data, drawing 150 goals per shape across seven shapes and three planner seeds. For the second set, we draw goals from disjoint source episodes and repeat both controllers with the same checkpoint, settings and 150-action limit.

For navigation we use PointMaze, the point-mass environment from D4RL \citep{fu2020d4rl}. We follow AdaJEPA's dynamics-shift evaluation on PointMaze-Medium, which uses data from \citet{wang2026straight}. We allow 100 actions per attempt and evaluate 150 paired goals under each of three settings, default dynamics, low mass and high damping. For both tasks, \Cref{sec:when} defines the cost of each attempt, including timeouts.

\subsection{Does memory bring pushing success forward?}
At action 30 the two sampling planners were within one goal of each other on both sets. At action 50, adding memory raised success from 450 to 505 goals on the first set and from 457 to 511 on the second (\Cref{fig:pushobj}). On the first set, each of the seven shapes gained goals from weight updates and gained further goals from adding memory (\Cref{fig:shape-at-50}). At action 150, the leads were 15 and 17 goals. The paired intervals at this deadline include zero (\Cref{fig:shape-curves}). Over the full attempt, CEM saved \resultnum{3.85 and 3.45 actions} per assigned goal. The gradient planner's saving on the first set did not repeat on the second (\Cref{tab:actions}).

\begin{table}[!htb]\centering
\caption{\textbf{Adding memory saves the sampling planner \textcolor{memoryblue}{three to four actions per attempt} on average.} Each set contains 1,050 paired pushing goals. Entries give mean actions saved relative to AdaJEPA's weight updates alone. With CEM, mean actions per attempt fell from 83.02 to 79.17 on the initial set and from 81.92 to 78.47 on the new set. Failures cost 150 actions. Brackets give retrospective paired 95\% bootstrap intervals, resampling target segments within each shape.}\label{tab:actions}
\small
\begin{tabular}{lcc}\toprule
Planner & First goal set & Fresh goal set\\\midrule
CEM & \resultnum{\textbf{3.85}} [1.77, 5.92] & \resultnum{\textbf{3.45}} [1.31, 5.60]\\
Gradient & 2.74 [0.59, 4.94] & $-0.59$ [$-2.68$, 1.50]\\\bottomrule
\end{tabular}\end{table}

\subsection{Do the early gains extend to navigation?}
\begin{figure}[!htb]\centering
\includegraphics[width=.96\linewidth]{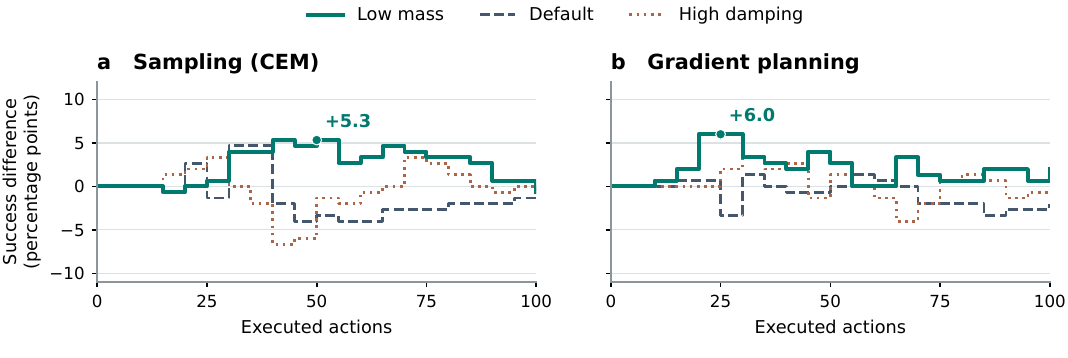}\par\smallskip
\includegraphics[width=.79\linewidth]{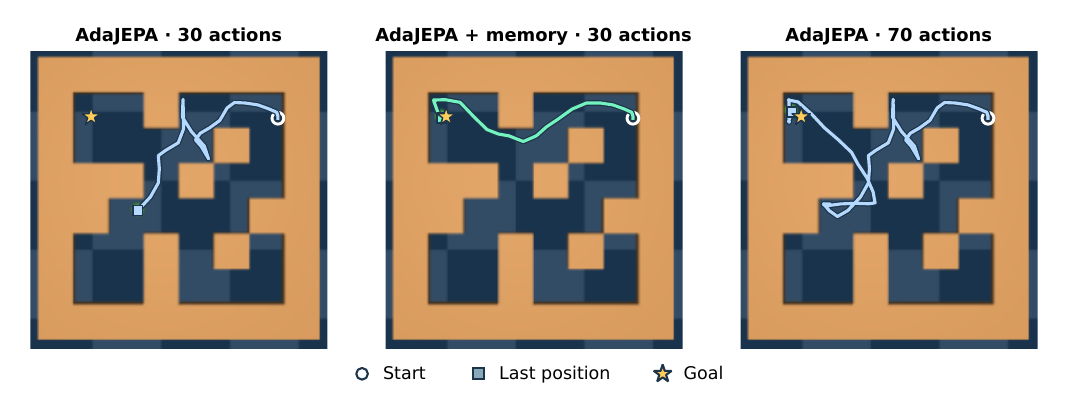}
\caption{\textbf{The early effect of memory in PointMaze depends on the dynamics.} The curves summarize 150 paired goals per condition and planner. In the low-mass setting, memory raised sampling successes from 108 to 116 by action 50 and gradient-planning successes from 35 to 44 by action 25. The three snapshots show one low-mass goal. Both sampling planners took the same first five actions, then reached the goal in 30 actions with memory and 70 with AdaJEPA alone. We selected the median saving among the 11 pairs where both finished and only memory had succeeded by action 50. Across all 150 low-mass sampling pairs, the median saving was zero (timeouts cost 100 actions).}\label{fig:pointmaze}
\end{figure}

We tested whether the early gains in pushing extend to navigation by comparing joint updates with AdaJEPA's weight updates on 150 paired PointMaze goals per dynamics condition. By action 50, the sampling planner with memory had reached \textcolor{lowmassteal}{eight more goals under low mass}, five fewer under default dynamics and two fewer under high damping (\Cref{fig:pointmaze}). At the 100-action deadline, it reached 363 of 450 goals across the three conditions, compared with 365 for AdaJEPA alone (\Cref{tab:suite}).

\subsection{Can memory alone improve a frozen world model?}
Holding the world-model weights fixed gives us a direct test of whether writing to memory can save actions. On 32 fresh L-block goals and 32 fresh square goals, each planner attempted each goal with observed writes, crossed writes, disabled writes, and vanilla AdaJEPA. Observed writes pair each executed action block with its measured ending. Crossed writes rotate the endings across recent actions and match the observed gradient norm in each layer. The first write is identical because only one transition is available. We independently replayed the commands from all 512 rollouts to reconstruct first success.

\begin{figure}[!htb]\centering
\includegraphics[width=.76\linewidth]{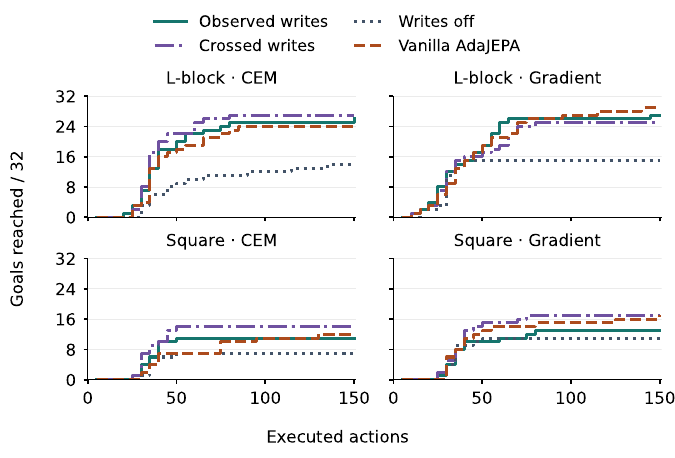}
\caption{\textbf{Writing to memory reduces the number of actions per attempt even when the world model is frozen.} On 32 new L-block goals and 32 new square goals, \textcolor{observedteal}{observed writes} saved 29.45 actions per attempt with CEM (paired 95\% interval 19.14 to 40.55) and 19.45 with gradient planning (6.72 to 31.80) relative to \textcolor{offslate}{disabled writes}. The four arms share starts, planner seeds and a 150-action limit. Intervals resample episodes within shape.}\label{fig:pairs}
\end{figure}

On the new L-block and square goals, enabling \textcolor{observedteal}{observed writes} saved \textcolor{observedteal}{29.45} actions per attempt with CEM and \textcolor{observedteal}{19.45} with gradient planning relative to \textcolor{offslate}{disabled writes} (\Cref{fig:pairs}). Crossing recent outcomes also improved on \textcolor{offslate}{disabled writes}. Under CEM, \textcolor{crossedpurple}{crossed writes} saved a further \textcolor{crossedpurple}{9.30} actions over \textcolor{observedteal}{observed writes} (paired 95\% interval 0.94 to 18.36). The evidence supports a benefit from writing, while the comparison leaves the content of a useful update open.

\begin{figure}[!htb]\centering
\includegraphics[width=.68\linewidth]{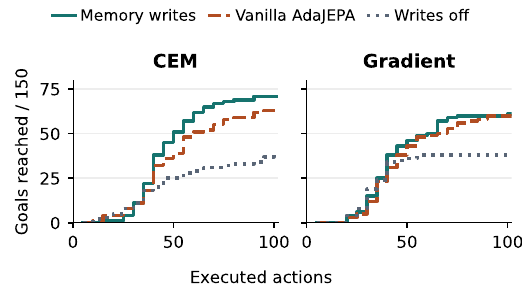}
\caption{\textbf{With a frozen world model, both planners reach more goals when they can write to memory.} On 150 paired I-block goals, frozen AdaJEPA with writes enabled reached 71 goals by action 100 under CEM, compared with 38 with writes disabled and 63 with AdaJEPA's usual weight updates. The corresponding counts for gradient planning were 61, 38 and 60. With CEM, writing gained 22.0 percentage points over disabled writes (paired 95\% interval 13.4 to 30.4) and 5.3 over adapting AdaJEPA ($-1.3$ to 12.0).}\label{fig:writes}
\end{figure}

The I-block gives a second check on the value of enabling writes (\Cref{fig:writes}). By action 100, writes raised CEM success from 38 to 71 goals on 150 draws from 147 source segments. AdaJEPA updating its own weights reached 63. On 84 separate seven-shape goals, adapting only the memory came within two successes of adapting the weights for both planners at action 100 (\Cref{tab:confirm}).

\subsection{How much do the gate and update settings matter?}\label{sec:gate-test}
Does memory need an action-dependent gate? In a separate ablation on 1,050 fresh goals, the primary comparison paired gated memory with an equally large memory whose read strength was fixed using separate calibration data. The gate saved 0.89 actions per attempt relative to this shared correction (paired 95\% interval $-0.97$ to $2.79$). This leaves open how much the gate adds beyond writable memory. \Cref{sec:gate-controls} gives the weight-only comparison and the smaller gate tests.

The comparison also depends on the weight update. We gave each controller the same six settings to choose from on 42 development goals, varying the predictor learning rate and the number of update steps per five actions. On 210 evaluation goals held out from tuning, tuned weight updates alone used 10.05 fewer actions per attempt than tuned updates with memory (paired 95\% interval 3.52 to 16.64). The savings in \Cref{fig:pushobj} are measured against AdaJEPA's standard one-step update.

\FloatBarrier
\section{Conclusion}
We study how a latent world model can adapt when every action used for learning counts against the budget for reaching a goal.
Feedback collected while pursuing a goal can help a planner reach it sooner. Adding writable memory to AdaJEPA's standard update saved the sampling planner three to four actions per attempt in simulated pushing. The paired trajectories show why an early lead can narrow at the deadline. On the fresh goal set, AdaJEPA eventually reached 79 of the 114 goals that only the planner with memory had reached by action 50. Even with the world-model weights fixed, enabling writes saved actions under both planners on the L-block and square goals. A question for future work is which corrections carry over to a new goal.

\FloatBarrier
\newcommand{\preprintbiburl}[1]{%
  \unskip\nobreak\hspace{.33em}\mbox{\href{#1}{\nolinkurl{#1}}}}
\AtBeginEnvironment{thebibliography}{\let\url\preprintbiburl}
\AddToHook{cmd/bibitem/before}{%
  \rightskip=0pt plus 2em\relax
  \renewcommand{\newblock}{\unskip\nobreak\hspace{.44em plus .18em minus .07em}}}
\setlength{\bibsep}{2.4pt plus .3pt}
\bibliographystyle{plainnat}
\bibliography{references}
\appendix
\section{Additional results}
\begin{figure}[H]\centering
\includegraphics[width=.73\linewidth]{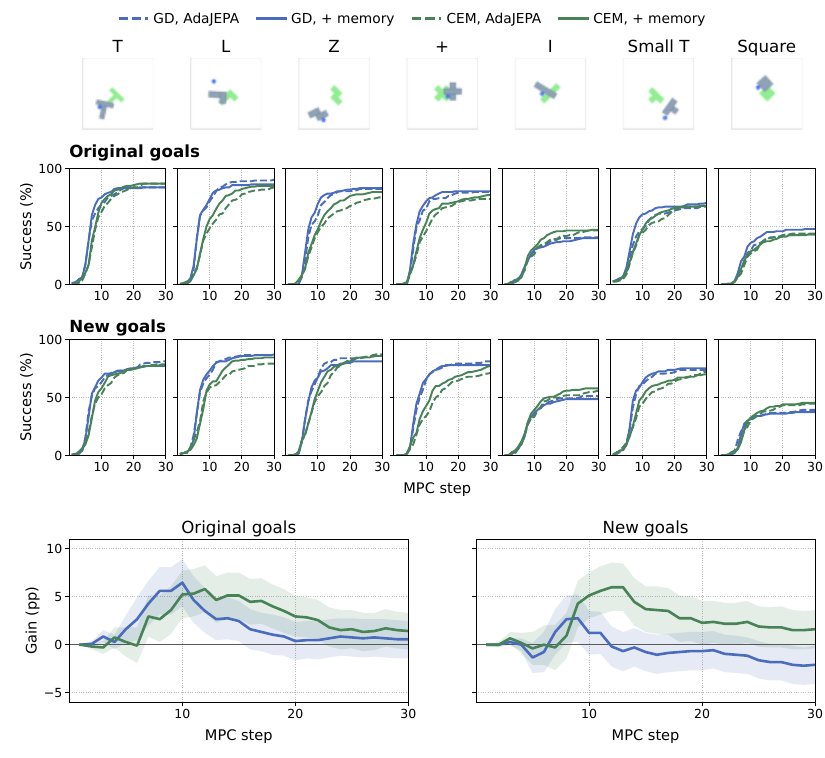}
\caption{\textbf{The sampling planner's lead with memory is larger at action 50 than at the final deadline on both goal sets.} Upper panels show pushing success for each object shape. Lower panels show the gain over AdaJEPA with weight updates alone. Across the two sets of 1,050 paired goals, CEM gained \textcolor{memoryblue}{55 and 54 goals by action 50} and 15 and 17 by action 150. Each replan executes five actions. Bands give pointwise paired 95\% intervals resampled within shape and seed.}\label{fig:shape-curves}
\end{figure}

\Cref{fig:shape-curves} gives per-shape success curves and compares both planners over the full action budget on the first and fresh goal sets.

\begin{figure}[H]\centering
\includegraphics[width=.90\linewidth]{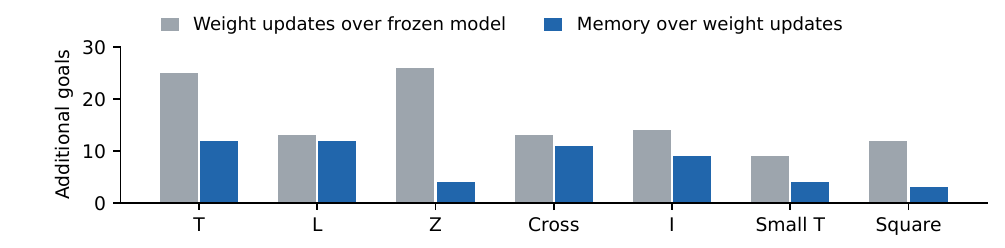}
\caption{\textbf{At action 50, memory helped on each of the seven shapes in the first goal set.} Each pair of bars shows the additional goals reached by enabling weight updates in the frozen model (gray), then adding memory to those updates (blue). Each shape contributed 150 attempts.}\label{fig:shape-at-50}
\end{figure}

\Cref{tab:suite} gives full-budget outcomes for all four environment families. For the layout shifts, \citet{wang2026adajepa} follow \citet{zhang2026hierarchical} and evaluate on mazes with previously unseen layouts.
\begin{table}[H]
\centering
\caption{\textbf{At the deadline, the sampling planner with memory reached more goals on both pushing evaluations and slightly fewer on both maze evaluations.} The 22 conditions cover 16,200 rollouts with AdaJEPA. Mem.\ updates only memory. Joint updates both AdaJEPA and memory. Maze layout uses validation trajectories for normalization.}
\label{tab:suite}
\smallskip
\begin{tabular}{@{}lrr rrr rrr@{}}
\toprule
 & & & \multicolumn{3}{c}{Sampling (CEM)} & \multicolumn{3}{c}{Gradient (GD)} \\
\cmidrule(lr){4-6}\cmidrule(l){7-9}
Condition & Actions & Goals & Vanilla & Mem. & Joint & Vanilla & Mem. & Joint \\
\midrule
Object shape & 150 & 1,050 & 718 & 689 & 733 & 734 & 708 & 740 \\
Image change & 150 & 1,050 & 697 & 675 & 728 & 677 & 652 & 671 \\
PointMaze dynamics & 100 & 450 & 365 & 368 & 363 & 363 & 361 & 362 \\
DiverseMaze layout & 100 & 150 & 81 & 77 & 80 & 93 & 93 & 104 \\
\bottomrule
\end{tabular}
\end{table}

\subsection{Updating only the memory}
A size screen selected the 12\,KiB memory from 12, 96 and 768\,KiB variants. On 84 reserved seven-shape goals per planner, the frozen model with this memory approached vanilla AdaJEPA's success counts at 100 actions (\Cref{tab:confirm}). The action savings in \Cref{tab:actions} are for joint updates.

\begin{table}[H]\centering
\caption{\textbf{Updating only memory brings both planners within two goals of updating the world model's weights by action 100.} Each planner attempted 84 reserved pushing goals with AdaJEPA (12 per shape). The memory-only arm updates 6,144 stored values, and adapting AdaJEPA updates 3,660,448 model parameters.}\label{tab:confirm}
\small\begin{tabular}{lrrrr}\toprule
&\multicolumn{2}{c}{CEM}&\multicolumn{2}{c}{Gradient}\\
Actions &55&100&55&100\\\midrule
Frozen + memory &43&58&52&57\\
Vanilla AdaJEPA &42&60&50&58\\
\bottomrule
\end{tabular}\end{table}

\subsection{Paired I-block replays}
\begin{figure}[H]\centering
\includegraphics[width=.59\linewidth]{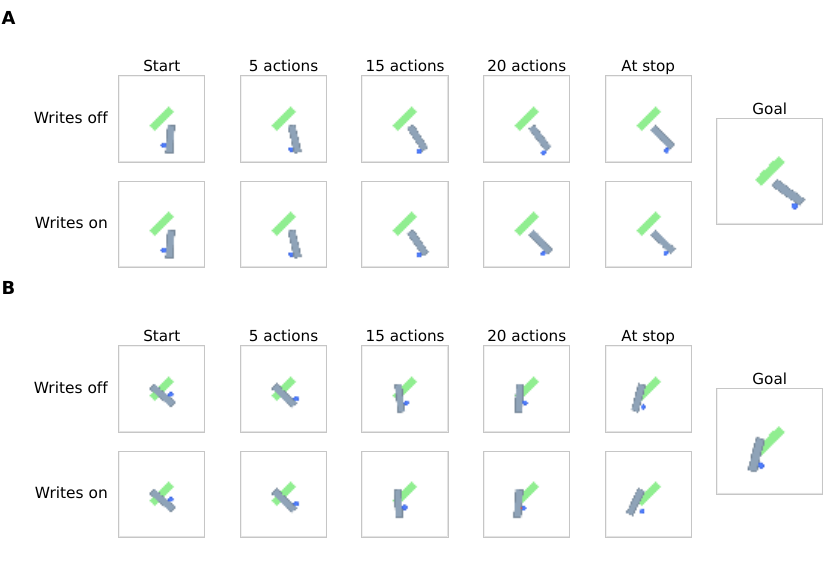}
\caption{\textbf{Writing to memory changes which goals the planner reaches, even when the total is the same.} With gradient planning and frozen AdaJEPA weights, each setting reached four of eight I-block goals. The first five actions matched within each pair. In A (episode 561), only the planner with writes reached the goal, at action 25. In B (episode 1630), only the planner with writes disabled reached it, at action 40. The green marker is fixed, and the target appears at right.}\label{fig:replay}
\end{figure}

\Cref{fig:replay} shows the two I-block goals whose outcomes changed when we enabled writes in an eight-goal replay.

\subsection{Additional gate controls}\label{sec:gate-controls}
The separate gate ablation also included a weight-only arm. By action 50 the sampling planner reached 538 of 1,050 goals with gated memory and 495 with standard weight updates alone. Gated memory saved 3.02 actions per attempt under a 150-action budget (equal weight per shape, paired 95\% interval 0.99 to 5.06).

On two independent sets of 84 fresh goals, the relative ordering of gated and unscaled shared memory changed (\Cref{tab:gate}). After calibrating the shared memory on separate data, the gate saved an estimated 2.56 actions on the second set (paired 95\% interval $-4.11$ to $9.35$).

\noindent\begin{minipage}[t]{.42\linewidth}\vspace{0pt}\centering\captionsetup{type=figure}
\includegraphics[width=\linewidth]{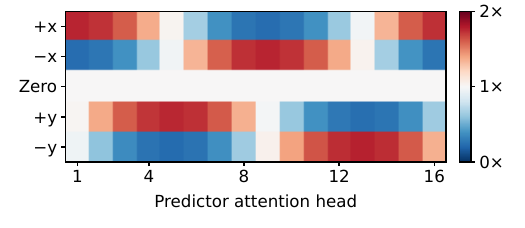}
\caption{\textbf{Action-dependent read strength.} Opposite $x$ pushes scale head~1 by $1.76$ and $0.24$. A zero command gives unit gain for every head.}\label{fig:gate-read}
\end{minipage}\hfill
\begin{minipage}[t]{.55\linewidth}\vspace{0pt}\centering\captionsetup{type=table}
\caption{\textbf{Mean actions per attempt on two sets of 84 goals.} Each memory has 6,144 values. Calibration matches the size of the first correction on separate data. Timeouts cost 150 actions.}\label{tab:gate}
\small\begin{tabular}{@{}lrr@{}}\toprule
CEM controller & Set 1 & Set 2\\\midrule
Weights alone & 75.48 & 85.06\\
Weights + gated memory & 77.02 & 75.60\\
Weights + shared memory & 72.20 & 78.33\\
Weights + calibrated shared memory & --- & 78.15\\\bottomrule
\end{tabular}
\end{minipage}\par

\subsection{Removing the gate at a 50-action deadline}
Two additional CEM controls revisit separate 168-goal subsets of the second pushing set and stop at action 50. With action-dependent writing in both arms, gated and shared reads each solved 87 goals. On the other subset, using the gate for both writing and reading solved 88 goals, versus 81 with constant gates for both. These short-budget comparisons reuse goals from \Cref{fig:pushobj}. The fresh 84-goal comparisons in \Cref{tab:gate} follow each controller to 150 actions.

\clearpage
\section{Extended related work}\label{sec:literature}
\paragraph{Adapting dynamics from experience.} Test-time training uses a self-supervised objective on incoming observations to adapt to a distribution shift \citep{sun2020ttt}. A controller facing unfamiliar dynamics can learn in advance how to update its dynamics model from recent transitions \citep{nagabandi2019adapt}. Context-aware dynamics models instead encode recent transitions as evidence about the current environment and condition future predictions on that representation \citep{lee2020context}. Both approaches motivate evaluating online adaptation on the physical transitions it actually receives. Our unit of evaluation is a single, uninterrupted attempt with a fixed action budget.

\paragraph{Where an update enters the planner.} AdaJEPA adapts selected encoder and predictor weights \citep{wang2026adajepa}. Sandwich-Residuals places residual modules around a frozen predictor \citep{soni2026sandwich}. Low-rank adaptation factorizes a weight update into two smaller matrices \citep{hu2022lora}. Our separate memory holds one vector per head. An action-dependent gate scales the contribution of that vector through the existing output projection, so blocking a write gives a paired control with the same backbone and planner.

\paragraph{Memory architectures.} Prefix-tuning learns continuous conditioning vectors \citep{li2021prefix}. Gist tokens summarize prompts for reuse, and Cartridges optimize an attention cache for repeated access to a corpus \citep{mu2023gist,eyuboglu2025cartridges}. Titans learns a neural memory during sequence processing \citep{behrouz2025titans}. Here the relevant lifetime is one attempt. Each write uses an executed movement and each read scores a candidate movement.
\end{document}